\documentclass[letterpaper]{article} 
\usepackage{aaai2026}  
\nocopyright           
\usepackage{times}  
\usepackage{helvet}  
\usepackage{courier}  
\usepackage[hyphens]{url}  
\usepackage{graphicx} 
\usepackage{natbib}  
\usepackage{caption} 
\usepackage{amsmath}
\usepackage{amssymb}
\usepackage{booktabs}
\usepackage{pgfplots}
\pgfplotsset{compat=1.17}
\newcommand{\Rset}{\{384,\allowbreak 512,\allowbreak 640,\allowbreak 768\}}
\title{When FLOP-based Latency Rankings Reverse Across Accelerator Generations}

\author{
    Goutham Ganesh Kumar\textsuperscript{\rm 1},
    Ashutosh Kumar\textsuperscript{\rm 2$\ast$},
    Aditya Ganesh Kumar\textsuperscript{\rm 3$\ast$},
    Avinash Anand\textsuperscript{\rm 4$\dagger$},
    Rajiv Ratn Shah\textsuperscript{\rm 5},
    Zhengkui Wang\textsuperscript{\rm 4},
    Sreehari Veeramachaneni\textsuperscript{\rm 1}
}
\affiliations{
    \textsuperscript{\rm 1}SSN College of Engineering, Chennai,\\
    \textsuperscript{\rm 2}Owl Autonomous Imaging, Inc.\textsuperscript{$\ddagger$}\\
    \textsuperscript{\rm 3} Independent Researcher,\\
    \textsuperscript{\rm 4}Singapore Institute of Technology,\\
    \textsuperscript{\rm 5}IIT Kanpur\\
    goutham2410102@ssn.edu.in, ak1825@rit.edu, adityaganeshkumar@outlook.com,\\
    \{avinash.anand, zhengkui.wang\}@singaporetech.edu.sg, rajivratn@iitk.ac.in, sreehariv@snuchennai.edu.in
}

\begin{document}
\maketitle
\begingroup
\renewcommand{\thefootnote}{\fnsymbol{footnote}}
\footnotetext[1]{These authors contributed equally.}
\footnotetext[2]{Corresponding author.}
\footnotetext[3]{Work done outside of Owl AI}
\endgroup

\begin{abstract}
FLOP counts are widely used as a hardware-independent proxy for inference cost, but execution latency depends on both arithmetic and data movement. For two workloads $a,b$ with $F_a<F_b$ operations and $Q_a>Q_b$ bytes of modeled traffic, the roofline model predicts a unique crossover machine balance $I_c^\star=F_b/Q_a$. It predicts lower latency for workload $a$ below the threshold and for workload $b$ above it. We test this prediction using two BF16 projection workloads with the same input and output widths: a dense projection and a two-stage projection with bottleneck width 512. Across seven tested token counts from 4,096 to 24,576, the two-stage block is faster on TPU v5p, with two-stage-to-dense timing ratios of 0.74–0.83, and slower on TPU v6e, with ratios of 1.05–1.18. At 2,048 tokens, both devices favor the two-stage block. The results demonstrate a cross-device latency-ranking reversal in a controlled workload and illustrate where the peak-specification roofline prediction can miss.
\end{abstract}

\section{Introduction}
When hardware measurements are unavailable, FLOPs are commonly used as a hardware-independent proxy for model efficiency~\cite{tan2019mnasnet, cai2018proxylessnas}. This is useful, but it does not guarantee that two candidates retain the same latency ordering on different accelerators. The roofline model~\cite{williams2009roofline} makes the source of the mismatch explicit. A workload has arithmetic intensity \(I=\frac{F}{Q}\), where $F$ is floating-point operation count, and $Q$ is the traffic crossing the relevant memory interface (communication bytes). An accelerator has machine balance \(I^\star=\frac{P}{B}\), where $P$ is peak throughput in FLOP/s, and $B$ is bandwidth in bytes/s. For $I>I^\star$, compute determines the roofline bound; for $I<I^\star$, memory traffic does.

\begin{figure}[t]
    \centering
    \includegraphics[width=\linewidth]{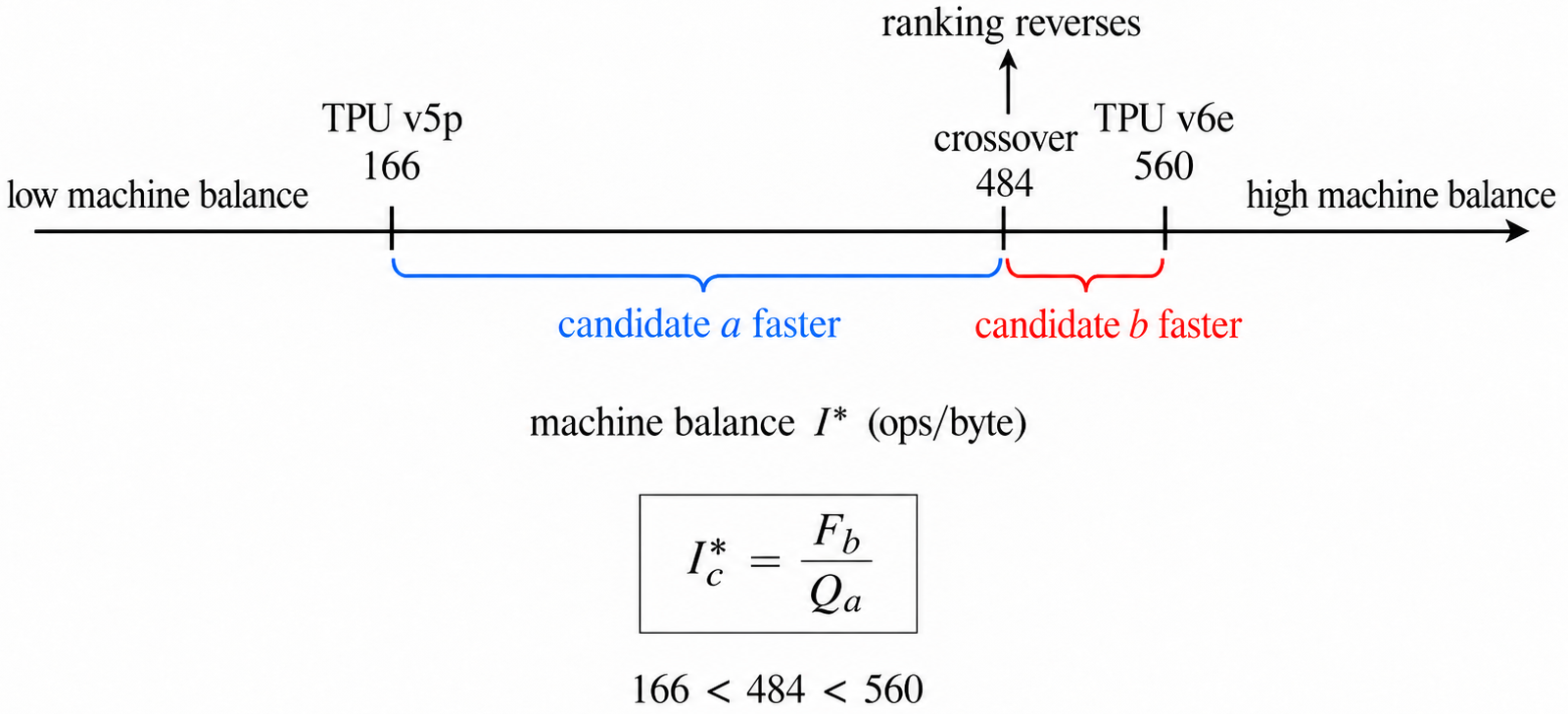}
    \caption{Machine-balance crossover where the model ranking reverses between TPU v5p and v6e.}
    \label{fig:schematic}
\end{figure}

The published specifications imply machine balances of approximately $166$ ops/byte for TPU v5p~\cite{tpuv5p} and $560$ ops/byte for TPU v6e~\cite{tpuv6e}. Thus, a workload can be compute-bound on one generation and memory-bound on the next without changing the model (as shown in Figure~\ref{fig:schematic}). Detailed accelerator models such as Timeloop~\cite{parashar2019timeloop} and SCALE-Sim~\cite{samajdar2020scalesim} estimate performance for specific mappings. Our goal is complementary, which is to derive a closed-form condition for ranking reversal across machines. Our contributions are: \textbf{(1)} we derive a closed-form machine-balance threshold, under the roofline model, at which two candidates with opposing FLOP and byte orderings exchange rank; \textbf{(2)} we construct a controlled matched-output-width MLP workload that realizes this tradeoff; and \textbf{(3)} we observe the predicted reversal in the rank-512 token sweep and evaluate ranking accuracy across four bottleneck widths on TPU v5p and v6e. Across a sweep of four ranks and seven token counts on both chips, the roofline crossover identifies the faster block in 49 of 55 configurations with a decided winner, compared with 37 for FLOPs alone and 32 for bytes alone, by selecting the proxy that applies on each chip.

\section{Related Work}
FLOPs are the default cost measure in efficient architecture design and neural architecture search, and several works show that they are an indirect measure of latency on a fixed device. ShuffleNet~V2~\cite{ma2018shufflenet} attributes the gap to memory access cost and platform characteristics, HarDNet~\cite{chao2019hardnet} finds inference latency proportional to memory traffic, and FasterNet~\cite{chen2023fasternet} traces it to low achieved FLOP/s caused by frequent memory access. \citet{dehghani2022efficiency} show more broadly that common cost indicators can contradict each other, and that reporting only one of them leads to incomplete conclusions. Hardware-aware search~\cite{tan2019mnasnet,cai2018proxylessnas,wu2019fbnet} and learned latency predictors such as nn-Meter~\cite{zhang2021nnmeter} avoid the proxy by measuring or predicting latency separately for each target device. Treating data movement as a first-class cost goes back to the I/O complexity analysis of \citet{hongkung1981}, and \citet{ivanov2021datamovement} show that data movement, rather than arithmetic, dominates transformer training time. These works establish that FLOPs can misrank candidates on a given device. They do not give a condition for when a ranking obtained on one accelerator reverses on another, which is what the crossover in this paper provides. When peak compute grows faster than memory bandwidth~\cite{gholami2024memorywall}, machine balance rises, making such crossovers relevant to hardware comparisons. We use the standard roofline bound to express the cross-device ranking condition for two workloads with opposing operation and traffic counts.

\section{The Ranking Flips at the Crossover}

For candidate $i$, the roofline-predicted latency is
\begin{equation}
t_i=
\max\left\{
\frac{F_i}{P},
\frac{Q_i}{B}
\right\}
\overset{I^\star=P/B}{=}
\frac{1}{B}
\max\left\{
\frac{F_i}{I^\star},
Q_i
\right\}.
\label{eq:roofline}
\end{equation}
Consider two candidates satisfying
\begin{equation}
    F_a<F_b \qquad Q_a>Q_b
    \label{eq:opposed}
\end{equation}
FLOPs prefer $a$, while byte traffic prefers $b$. Their arithmetic intensities satisfy
\[
I_a=\frac{F_a}{Q_a}
<
I_b=\frac{F_b}{Q_b}.
\]
For $I^\star<I_a$, both candidates are compute-bound and $a$ is faster. For $I^\star>I_b$, both are memory-bound and $b$ is faster. Inside the mixed regime $I_a<I^\star<I_b$, the candidate $a$ is memory-bound while $b$ remains compute-bound. Equating their latencies gives the unique crossover,
\begin{equation}
    I_c^\star=\frac{F_b}{Q_a}
    \label{eq:crossover}
\end{equation}
because $F_a<F_b$ and $Q_a>Q_b$, $I_a<I_c^\star<I_b$.
Therefore, excluding equality, \(
I^\star<I_c^\star \Rightarrow t_a<t_b,
\space I^\star>I_c^\star \Rightarrow t_b<t_a\)
the two accelerators with $I_1^\star<I_2^\star$ disagree exactly when
\(I_1^\star<I_c^\star<I_2^\star\).

\section{Controlled TPU Experiment}

We instantiate the tradeoff in Equation~\ref{eq:opposed} with two BF16 MLP blocks operating on $M$ tokens of width $K=768$, both with output width $N=4096$: a dense $768\!\rightarrow\!4096$ layer and a low-rank $768\!\rightarrow\!R\!\rightarrow\!4096$ block. The low-rank block has fewer FLOPs exactly when $R(K+N)<KN$, i.e., below the breakeven rank $R^\dagger=KN/(K+N)\approx647$; we use $R=512$. The purpose of this pair is not to claim functional interchangeability but to construct a controlled workload in which the lower-FLOP candidate moves more bytes.

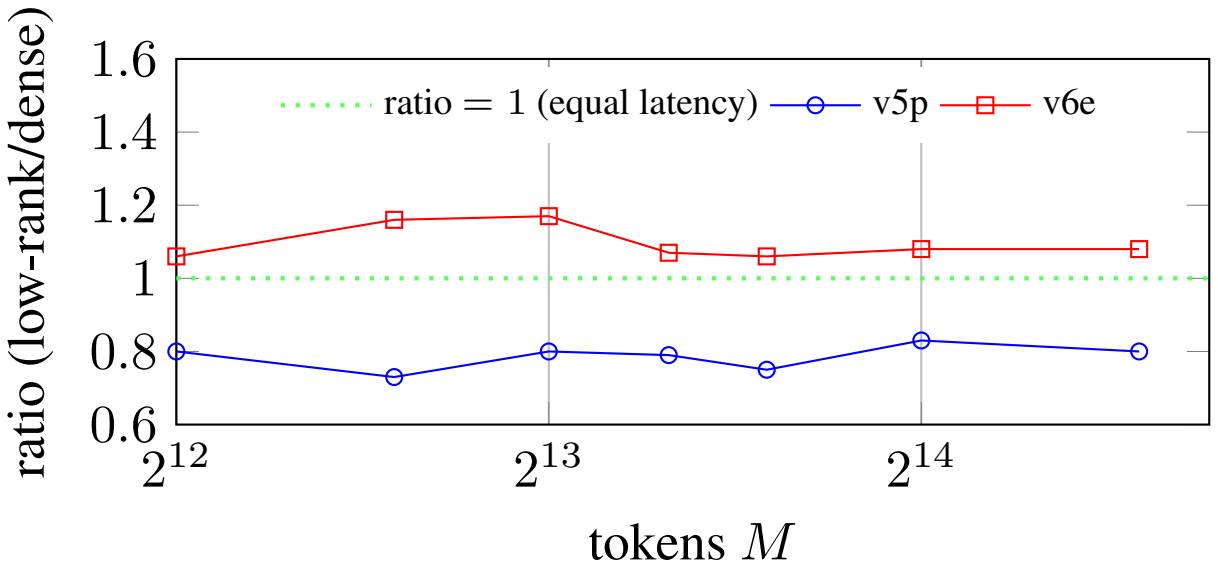
\begin{figure}[t]
\centering
\begin{tikzpicture}
\begin{axis}[
  width=\linewidth, height=4cm,
  xlabel={tokens $M$}, ylabel={ratio (low-rank/dense)},
  xmode=log, log basis x=2,
  xmin=4096, xmax=28000, ymin=0.6, ymax=1.6,
  xtick={4096,8192,16384},
  xmajorgrids=true, ymajorgrids=false,
  legend style={font=\scriptsize, draw=none, at={(0.5,0.98)}, anchor=north}, legend columns=3,
]
\addplot[green!65!white, thick, dotted] coordinates {(4096,1.0)(28000,1.0)};
\addlegendentry{ratio $=1$ (equal latency)}
\addplot+[mark=o, mark size=1.5pt, color=blue]
  coordinates {(4096,0.80)(6144,0.73)(8192,0.80)(10240,0.79)(12288,0.75)(16384,0.83)(24576,0.80)};
\addlegendentry{v5p}
\addplot+[mark=square, mark size=1.5pt, color=red]
  coordinates {(4096,1.06)(6144,1.16)(8192,1.17)(10240,1.07)(12288,1.06)(16384,1.08)(24576,1.08)};
\addlegendentry{v6e}
\end{axis}
\end{tikzpicture}
\caption{Ratio at \(R{=}512\) across token counts \(M{=}4096\)--\(24576\). v5p stays below 1.0 (low-rank faster) and v6e stays above 1.0 (dense faster) at every \(M\) shown.}
\label{fig:sweep}
\end{figure}

To make the modeled traffic follow this construction, an optimization barrier forces the intermediate activation to be materialized, and weights are duplicated per batch element rather than reused. We run the same code on one TPU v5p and one v6e chip; all quantities are per batch element. Timings are the median of 20 runs after one warm-up. At $M=4096$, the low-rank block requires $20.40$ GFLOPs and $53.2$ MB, while the dense block requires $25.77$ GFLOPs and $46.1$ MB (Table~\ref{tab:tpu}). Their arithmetic intensities are therefore approximately $383$ and $559$ ops/byte, respectively. Equation~\ref{eq:crossover} gives
\[
I_c^\star=\frac{25.77\ \mathrm{GFLOP}}{53.2\ \mathrm{MB}}
\approx 484\ \mathrm{ops/byte},
\]
which lies between the two TPU machine balances: \(166 < 484 < 560\). As predicted, the low-rank block is faster on v5p but slower on v6e. The measured latency ratios are
\[
\frac{t_a}{t_b}=0.82 \quad \text{(v5p)},
\qquad
\frac{t_a}{t_b}=1.05 \quad \text{(v6e)}.
\]
We also sweep $M=4096$--24576, and show in Figure~\ref{fig:sweep}, that the reversal is not confined to a single token count.

\begin{table}[t]
\centering
\small
\setlength{\tabcolsep}{3.5pt}
\begin{tabular}{lrrrrr}
\toprule
Block & GFLOP & MB & $I$ & $t_{\rm v5p}$ & $t_{\rm v6e}$\\
& & & (ops/B) & ($\mu$s) & ($\mu$s)\\
\midrule
Low-rank $a$ & 20.40 & 53.2 & 383 & \textbf{69.5} & 52.6\\
Dense $b$    & 25.77 & 46.1 & 559 & 84.4 & \textbf{50.2}\\
\bottomrule
\end{tabular}
\caption{Measured latency on real TPU hardware at $M=4096$, $R=512$. FLOPs alone prefer the low-rank block on both devices; measured latency does not. Latencies for all $M$ are in Table~\ref{tab:full}.}
\label{tab:tpu}
\end{table}

\subsection{Measurement Details}
All measurements use Google Cloud TPU VMs, a v5p-8 slice and a v6e-4 slice with four chips each, on the \texttt{v2-alpha-tpuv5} and \texttt{v2-alpha-tpuv6e} runtimes with JAX~0.6.2, jaxlib~0.6.2, and libtpu~0.0.17. Each configuration is compiled with \texttt{jax.jit} over \texttt{jax.vmap} on a batch of eight independent instances, each with its own randomly initialized weights, so that byte traffic scales with the batch instead of being amortized across it. No sharding is used, so every measurement is single-chip latency. All latencies are medians in $\mu$s on a single chip, per instance (batch of $8 \div 8$); ratio $=$ lowrank/dense. The machine balances use the published per-chip peak BF16 throughput and HBM bandwidth, $459$ TFLOP/s and $2765$ GB/s for v5p, and $918$ TFLOP/s and $1638$ GB/s for v6e~\cite{tpuv5p,tpuv6e}. Tables~\ref{tab:tpu} and~\ref{tab:full} are from a single run at $R=512$; Figures~\ref{fig:sweep}--\ref{fig:rsweep-v6e} are from a separate sweep over $R\in\Rset$, whose $R=512$ ratios differ from Table~\ref{tab:full} by at most $0.06$ on v5p and $0.01$ on v6e.

\section{Where the Two Accelerators Disagree}
\begin{figure}[t]
\centering
\begin{tikzpicture}
\begin{axis}[
  width=\linewidth, height=4.5cm,
  xlabel={rank $R$}, ylabel={ratio (low-rank/dense)},
  xmin=128, xmax=800, ymin=0.2, ymax=1.4,
  xtick={128,256,384,512,640,768},
  xmajorgrids=false, ymajorgrids=false,
  clip=false,
  ytick={0.4,0.6,0.8,1.0,1.2},
  legend style={font=\scriptsize, draw=none, at={(0.5,1.03)}, anchor=south, /tikz/column sep=0.1cm},
  legend columns=3,
]
\addplot[fill=black!8, draw=none, forget plot] coordinates {(240.9,0.2)(646.7,0.2)(646.7,1.4)(240.9,1.4)} \closedcycle;
\addplot[black, dashed, forget plot] coordinates {(240.9,0.2)(240.9,1.4)};
\addplot[black, dashed, forget plot] coordinates {(646.7,0.2)(646.7,1.4)};
\addplot[green!65!white, thick, dotted, forget plot] coordinates {(128,1.0)(800,1.0)};
\addplot[blue, thick, forget plot] coordinates {(128,0.278)(800,1.237)};
\addplot[red, thick, forget plot] coordinates {(128,0.936)(800,1.316)};
\addplot[only marks, mark=o, mark size=1.5pt, color=blue, forget plot]
  coordinates {(384,0.67)(512,0.80)(640,0.94)(768,1.14)};
\addplot[only marks, mark=square, mark size=1.5pt, color=red, forget plot]
  coordinates {(384,0.95)(512,1.06)(640,1.19)(768,1.12)};
\addlegendimage{line legend, green!65!white, thick, dotted}\addlegendentry{ratio $=1$ (equal latency)}
\addlegendimage{line legend, blue, thick}\addlegendentry{v5p roofline}
\addlegendimage{only marks, mark=o, mark size=1.5pt, color=blue}\addlegendentry{v5p measured}
\addlegendimage{empty legend}\addlegendentry{}
\addlegendimage{line legend, red, thick}\addlegendentry{v6e roofline}
\addlegendimage{only marks, mark=square, mark size=1.5pt, color=red}\addlegendentry{v6e measured}
\node[anchor=south west, font=\scriptsize] at (axis cs:240.9,0.2) {$R_Q$};
\node[anchor=south east, font=\scriptsize] at (axis cs:646.7,0.2) {$R^\dagger$};
\node[anchor=center, font=\scriptsize] at (axis cs:444,0.34) {v5p and v6e disagree};
\end{axis}
\end{tikzpicture}
\caption{Predicted and measured ratio at $M=4096$ against rank $R$. Lines are the roofline prediction of Equation~\ref{eq:roofline}; markers are the measurements of the rank sweep. The ratio crosses $1$ at $R_Q$ on v6e and at $R^\dagger$ on v5p (Equation~\ref{eq:band}), so the accelerators are predicted to rank the blocks oppositely in the shaded band $R_Q<R<R^\dagger$. Outside it both prefer the same block.}
\label{fig:phase}
\end{figure}
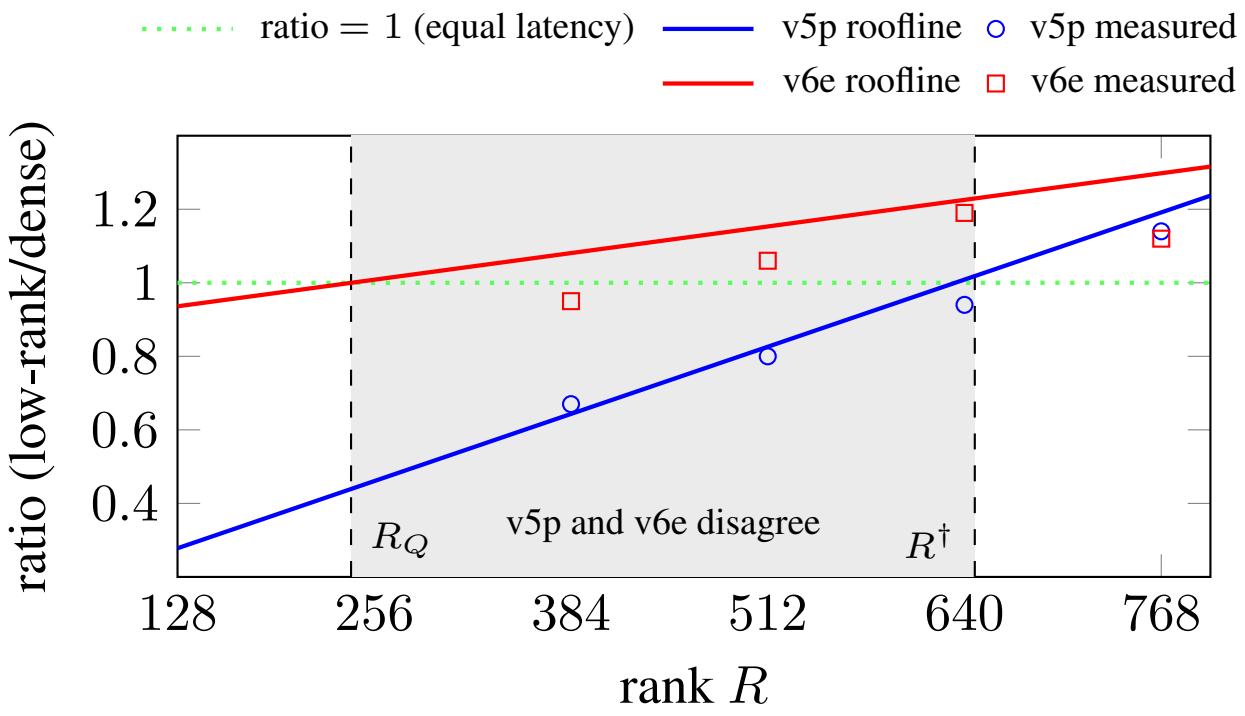

For the workload above, let $a$ be the low-rank block and $b$ the dense block. With each tensor crossing HBM once and the intermediate activation written and read once,
\begin{equation}
\begin{aligned}
F_a&=2MR(K+N), \qquad F_b=2MKN,\\
Q_a&=s\,(MK+KR+2MR+RN+MN),\\
Q_b&=s\,(MK+KN+MN),
\end{aligned}
\label{eq:fq}
\end{equation}
where $s$ is the number of bytes per element ($s=2$ for BF16). The orderings of Equation~\ref{eq:opposed} hold exactly when
\begin{equation}
R_Q=\frac{KN}{K+2M+N}<R<\frac{KN}{K+N}=R^\dagger,
\label{eq:band}
\end{equation}
where the lower bound is $Q_a=Q_b$ and the upper bound is $F_a=F_b$. Inside this band, Equation~\ref{eq:crossover} becomes, for BF16,
\begin{equation}
I_c^\star=\frac{MKN}{M(K+2R+N)+R(K+N)},
\label{eq:icmr}
\end{equation}
which decreases with $R$ and increases with $M$ toward $KN/(K+2R+N)$. For $R=512$, $I_c^\star$ rises from $443$ at $M=2048$ to $525$ at $M=24576$ and never exceeds $534$, so it stays between the machine balances of v5p and v6e for every $M\ge2048$. Figure~\ref{fig:phase} shows the predicted ratio at $M=4096$ as the rank varies. On v5p the ratio crosses $1$ at $R^\dagger$ and on v6e at $R_Q$, so the two accelerators are predicted to rank the blocks oppositely for $R_Q<R<R^\dagger$, which is $241<R<647$ at $M=4096$. The low-rank block is faster on both accelerators below this band, while the dense block is faster above it.

\section{Results Across Token Counts and Ranks}
Table~\ref{tab:full} lists all eight token counts at $R=512$. From $M=4096$ to 24576, the measured ratio is 0.74--0.83 on v5p and 1.05--1.18 on v6e. Equation~\ref{eq:roofline} predicts $0.79$ on v5p, where both blocks are compute-bound and the ratio reduces to $F_a/F_b$ at every $M$, and $1.07$--$1.15$ on v6e, where the low-rank block is memory-bound. At $M=4096$, $I_b\approx I^\star_{\rm v6e}$, so on v6e both blocks are memory-bound and the predicted ratio is $Q_a/Q_b$. The absolute latencies are $1.11$--$1.78\times$ the roofline values over this range, with the gap narrowing as $M$ grows; the ratios still match because both blocks lose a similar fraction of peak.

Figures~\ref{fig:rsweep-v5p} and~\ref{fig:rsweep-v6e} extend the sweep to $R\in\Rset$. To test the condition across all of these configurations, we compare three predictors of which block is faster: FLOPs alone, which picks the block with fewer operations; bytes alone, which picks the block with less traffic; and the roofline of Equation~\ref{eq:roofline}, which compares $t_a$ and $t_b$ at each accelerator's machine balance. Table~\ref{tab:predictors} counts how often each picks the measured faster block. FLOPs alone is correct in 26 of 28 configurations on v5p but only 11 of 27 on v6e, and bytes alone shows the reverse pattern, 9 of 28 and 23 of 27. The roofline matches FLOPs on v5p and bytes on v6e, and is correct in 49 of 55 configurations overall. Because v5p's machine balance lies below the arithmetic intensity of every swept block, the roofline there always agrees with FLOPs, and on v6e it agrees with bytes in every swept configuration. The 49 of 55 is therefore not a gain over the better proxy on each chip; the value of $I_c^\star$ is that it identifies which proxy to trust on a given accelerator.

\begin{table}[t]
\centering
\small
\begin{tabular}{r rrr rrr}
\toprule
& \multicolumn{3}{c}{v5p} & \multicolumn{3}{c}{v6e} \\
\cmidrule(lr){2-4}\cmidrule(lr){5-7}
\(M\) & dense & lowrank & ratio & dense & lowrank & ratio \\
\midrule
2048  & 51.9  & 46.1  & 0.89 & 35.8  & 32.1  & 0.89 \\
4096  & 84.4  & 69.5  & 0.82 & 50.2  & 52.6  & 1.05 \\
6144  & 120.2 & 95.6  & 0.79 & 68.1  & 78.9  & 1.16 \\
8192  & 151.0 & 119.2 & 0.79 & 82.9  & 98.3  & 1.18 \\
10240 & 168.4 & 139.3 & 0.83 & 98.2  & 104.5 & 1.06 \\
12288 & 229.8 & 171.0 & 0.74 & 115.1 & 123.2 & 1.07 \\
16384 & 262.1 & 218.6 & 0.83 & 146.5 & 158.7 & 1.08 \\
24576 & 374.3 & 306.9 & 0.82 & 212.9 & 230.5 & 1.08 \\
\bottomrule
\end{tabular}
\caption{Measured latencies (\(\mu\)s) for the matched-width shape, \(768{\to}4096\) dense vs.\ \(768{\to}512{\to}4096\) low-rank. Ratio \(=\) lowrank/dense. v5p favors low-rank at every \(M\); v6e favors low-rank only at \(M{=}2048\) and favors dense from \(M{=}4096\) onward.}
\label{tab:full}
\end{table}

\begin{table}[t]
\centering
\small
\begin{tabular}{lrrr}
\toprule
Predictor & v5p & v6e & Total\\
\midrule
FLOPs alone & 26/28 & 11/27 & 37/55\\
Bytes alone & 9/28 & 23/27 & 32/55\\
Roofline (Eq.~\ref{eq:roofline}) & 26/28 & 23/27 & 49/55\\
\bottomrule
\end{tabular}
\caption{Number of rank-sweep configurations in which each predictor picks the measured faster block, over $R\in\Rset$ and $M=4096$--24576. One configuration with a measured ratio of 1.00 has no winner.}
\label{tab:predictors}
\end{table}

\begin{figure}[t]
\centering
\begin{tikzpicture}
\begin{axis}[
  width=\linewidth, height=4.5cm,
  xlabel={tokens $M$}, ylabel={ratio (low-rank/dense)},
  xmode=log, log basis x=2,
  xmin=4096, xmax=28000, ymin=0.5, ymax=2.0,
  xtick={4096,8192,16384},
  xmajorgrids=true, ymajorgrids=false,
  legend style={font=\scriptsize, draw=none, at={(0.5,0.98)}, anchor=north}, legend columns=3,
]
\addplot[green!65!white, thick, dotted] coordinates {(4096,1.0)(28000,1.0)};
\addlegendentry{ratio $=1$ (equal latency)}
\addplot+[mark=o, mark size=1.5pt, color=teal]
  coordinates {(4096,0.67)(6144,0.64)(8192,0.64)(10240,0.67)(12288,0.56)(16384,0.65)(24576,0.64)};
\addlegendentry{$R{=}384$}
\addplot+[mark=o, mark size=1.5pt, color=blue]
  coordinates {(4096,0.80)(6144,0.73)(8192,0.80)(10240,0.79)(12288,0.75)(16384,0.83)(24576,0.80)};
\addlegendentry{$R{=}512$}
\addplot+[mark=o, mark size=1.5pt, color=orange]
  coordinates {(4096,0.94)(6144,0.96)(8192,0.94)(10240,1.02)(12288,0.87)(16384,1.02)(24576,0.95)};
\addlegendentry{$R{=}640$}
\addplot+[mark=o, mark size=1.5pt, color=red]
  coordinates {(4096,1.14)(6144,1.22)(8192,1.19)(10240,1.21)(12288,1.14)(16384,1.15)(24576,1.12)};
\addlegendentry{$R{=}768$}
\end{axis}
\end{tikzpicture}
\caption{v5p ratio across token counts \(M\) for \(R \in \Rset\) on the matched-width shape. Low-rank is faster at \(R{=}384\) and 512, near parity at \(R{=}640\) (0.87--1.02, just below the FLOP breakeven \(R^\dagger{\approx}647\)), and slower at \(R{=}768\), as expected on a compute-bound chip.}
\label{fig:rsweep-v5p}
\end{figure}
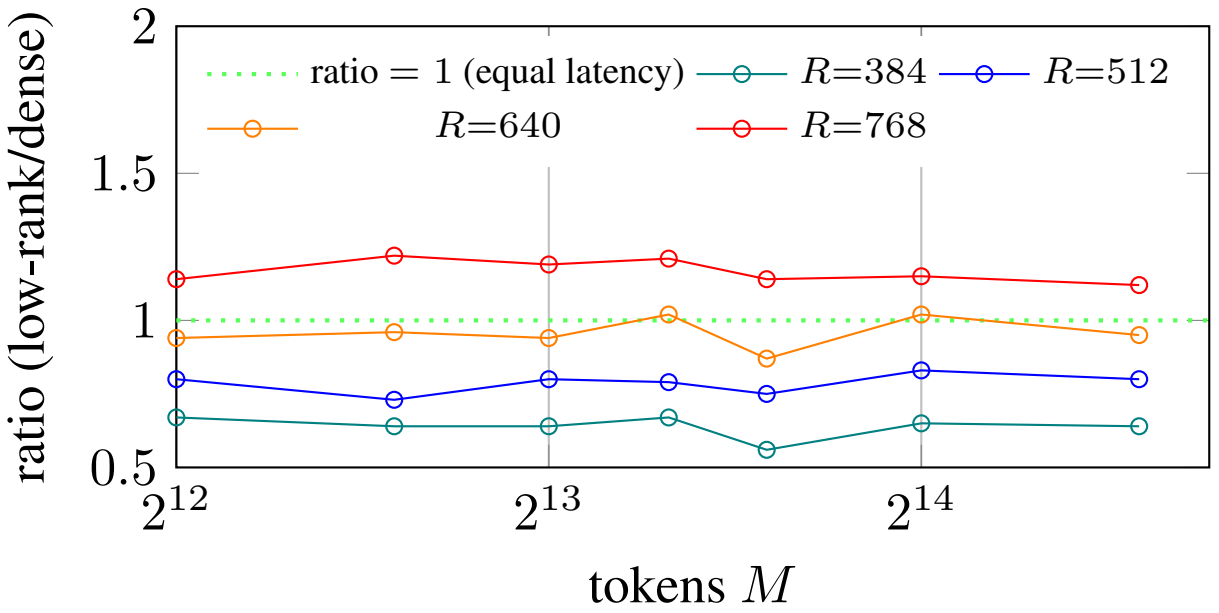

\begin{figure}[t]
\centering
\begin{tikzpicture}
\begin{axis}[
  width=\linewidth, height=4.5cm,
  xlabel={tokens $M$}, ylabel={ratio (low-rank/dense)},
  xmode=log, log basis x=2,
  xmin=4096, xmax=28000, ymin=0.5, ymax=2.3,
  xtick={4096,8192,16384},
  xmajorgrids=true, ymajorgrids=false,
  legend style={font=\scriptsize, draw=none, at={(0.5,0.98)}, anchor=north}, legend columns=3,
]
\addplot[green!65!white, thick, dotted] coordinates {(4096,1.0)(28000,1.0)};
\addlegendentry{ratio $=1$ (equal latency)}
\addplot+[mark=square, mark size=1.5pt, color=teal]
  coordinates {(4096,0.95)(6144,0.99)(8192,1.12)(10240,0.89)(12288,0.88)(16384,1.00)(24576,1.02)};
\addlegendentry{$R{=}384$}
\addplot+[mark=square, mark size=1.5pt, color=blue]
  coordinates {(4096,1.06)(6144,1.16)(8192,1.17)(10240,1.07)(12288,1.06)(16384,1.08)(24576,1.08)};
\addlegendentry{$R{=}512$}
\addplot+[mark=square, mark size=1.5pt, color=orange]
  coordinates {(4096,1.19)(6144,1.29)(8192,1.41)(10240,1.22)(12288,1.21)(16384,1.23)(24576,1.22)};
\addlegendentry{$R{=}640$}
\addplot+[mark=square, mark size=1.5pt, color=red]
  coordinates {(4096,1.12)(6144,1.35)(8192,1.38)(10240,1.25)(12288,1.33)(16384,1.25)(24576,1.26)};
\addlegendentry{$R{=}768$}
\end{axis}
\end{tikzpicture}
\caption{v6e ratio across token counts \(M\) for \(R \in \Rset\), same color scheme as Figure~\ref{fig:rsweep-v5p}. At \(R{=}384\), \(I_c^\star\) is 517--551 ops/byte, just below v6e's machine balance of 560, so the roofline predicts dense faster by only 2--8\%; the measured ratio straddles 1.0 (0.88--1.12), consistent with fixed costs dominating this close to the boundary.}
\label{fig:rsweep-v6e}
\end{figure}
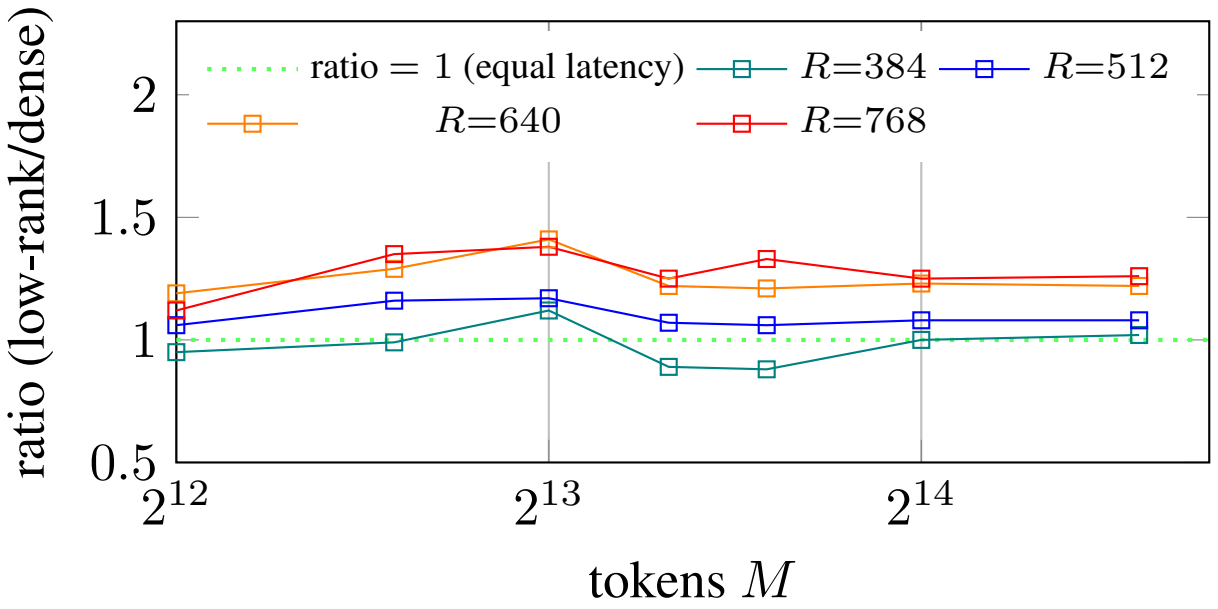

\section{Discussion and Limitations}

The experiment is deliberately controlled. Forcing materialization and duplicating weights makes the byte ordering explicit, but it is not intended to represent every compiler-optimized MLP deployment. In ordinary execution, fusion, caching, tiling, layout, and effective bandwidth change the realized $Q$, and therefore the practical crossover.

The roofline also omits fixed costs. At $M=2048$, it gives $I_c^\star\approx443$, inside the window, yet v6e also favors the low-rank block (ratio 0.89; Table~\ref{tab:full}). At this size both blocks run in tens of microseconds, where fixed per-call costs that the roofline omits likely dominate. Sweeping the rank behaves as predicted (Figures~\ref{fig:rsweep-v5p}--\ref{fig:rsweep-v6e}): on v5p the low-rank block wins at $R\le512$, is near parity at $R=640$, and loses at $R=768>R^\dagger$, while on v6e dense already wins from $R=512$.

The main conclusion is therefore not that FLOPs are unusable, but that their induced ranking is hardware-stable only when the relevant compute/memory tradeoff does not cross an accelerator's machine balance. Reporting both $F$ and $Q$, together with the crossover exposes when a ranking should be expected to change across hardware generations.

\raggedbottom
\section{Conclusion}
For two candidates that trade operations for bytes, a FLOPs ranking holds only on accelerators whose machine balance lies below the crossover $I_c^\star=F_b/Q_a$, and reverses on accelerators above it. TPU v5p and v6e bracket this crossover for a rank-512 factorization of a $768\!\rightarrow\!4096$ layer, and the measured ranking reverses between them at every token count from 4096 to 24576. Across a rank sweep on both accelerators, the roofline identifies the faster block in 49 of 55 configurations, compared with 37 for FLOPs alone. Since $I_c^\star$ needs only $F$ and $Q$, reporting both alongside a model ranking is enough to check whether that ranking will transfer to a given accelerator.

\renewcommand{\bibfont}{\scriptsize}
\setlength{\bibsep}{0pt}

\end{document}